\documentclass[conference]{IEEEtran}
\IEEEoverridecommandlockouts

\usepackage{cite}
\usepackage{amsmath,amssymb,amsfonts}
\usepackage{algorithmic}
\usepackage{graphicx}
\usepackage{textcomp}
\usepackage{xcolor}
\def\BibTeX{{\rm B\kern-.05em{\sc i\kern-.025em b}\kern-.08em
    T\kern-.1667em\lower.7ex\hbox{E}\kern-.125emX}}
\begin{document}

\title{Multi-Scale Spatio-Temporal Alignment-Enhanced Mamba for End-diastolic and End-systolic Frame Detection in Echocardiography}

\author{
\parbox{\textwidth}{\centering
Kangyang Cao$^{1,\dagger}$,
Rebecca Sin Tung Li$^{2, 3\dagger}$,
Kang Zhou$^{1}$,
Yuhao Huang$^{1}$,
Xue Li$^{4}$,
Randolph Hung Leung Wong$^{5}$,\\
Alex Pui Wai Lee$^{6}$,
Kevin Kei Ching Hung$^{2,3}$,
Ling Yan Leung$^{2}$,
Colin A Graham$^{2,3}$,\\
Hongbin Liu$^{1}$,
Gaofeng Meng$^{1,*}$

\vspace{4pt}

{\small\itshape
$^{1}$Centre for Artificial Intelligence and Robotics, Hong Kong Institute of Science \& Innovation,\\
Chinese Academy of Sciences, Hong Kong SAR, China.\\
$^{2}$Accident and Emergency Medicine Academic Unit, Department of Surgery, CU Medicine, The Chinese University of Hong Kong, Hong Kong SAR.\\
$^{3}$Accident and Emergency Department, Prince of Wales Hospital, Hospital Authority, Hong Kong SAR.\\
$^{4}$Beijing Huairou Hospital of Traditional Chinese Medicine, China.\\
$^{5}$Division of Cardiothoracic Surgery, Department of Surgery, CU Medicine, The Chinese University of Hong Kong, Hong Kong SAR.\\
$^{6}$Department of Medicine \& Therapeutics, CU Medicine, The Chinese University of Hong Kong, Hong Kong SAR.\\
$^{\dagger}$These authors contributed equally to this work.\\
$^{*}$Corresponding author: Gaofeng Meng (gaofeng.meng@cair-cas.org.hk)
}
}
}

\maketitle

\begingroup
\renewcommand{\thefootnote}{}
\footnotetext{\scriptsize\linespread{0.88}\selectfont
\textcopyright~2026 IEEE. Personal use of this material is permitted.
Permission from IEEE must be obtained for all other uses, in any current or
future media, including reprinting/republishing this material for advertising
or promotional purposes, creating new collective works, for resale or
redistribution to servers or lists, or reuse of any copyrighted component
of this work in other works.}
\addtocounter{footnote}{-1}
\endgroup

\begin{abstract}
Clinical echocardiogram analysis relies on accurate identification of end-diastolic (ED) and end-systolic (ES) frames. 
Existing end-to-end ED/ES detection methods mainly focus on temporal modeling for sequence-level representations, but largely overlook multi-scale spatial cues, thereby limiting the effective exploitation of spatio-temporal information and overall performance.
In this paper, we propose a Multi-scale Spatio-Temporal Alignment-enhanced Mamba (MSTA-Mamba) framework for ED detection in parasternal long-axis (PLAX) and ED/ES detection in apical 4-chamber (A4C) videos. 
Based on a MambaVision backbone, our MSTA-Mamba can naturally capture long-term temporal dependencies. 
We then design a Temporal Context Mixer (TCM) to model short-term motion patterns, while multi-scale spatial features are extracted from different stages of the backbone.
A Spatio-Temporal Alignment (STA) module is further introduced to align temporal information across spatial scales.
Finally, a Key Cycle Constraint Loss (KCCL) is proposed to enhance cardiac periodicity learning.
Extensive experiments on two large datasets, including the in-house Point-of-Care Ultrasound (POCUS) and public EchoNet-Dynamic, demonstrate that MSTA-Mamba achieves superior performance over existing state-of-the-art methods.
Compared with the strongest competing methods, MSTA-Mamba reduces ED localization MAE from 2.272 to 1.267 frames on POCUS, from 2.072 to 1.868 frames on EchoNet-Dynamic, and reduces EchoNet-Dynamic ES MAE from 2.348 to 2.036 frames. The code is publicly available at https://github.com/ChanAndy/MSTA-Mamba.

\end{abstract}


\section{Introduction}

Echocardiography is a widely used non-invasive imaging modality enabling real-time cardiac assessment~\cite{kong2016recognizing}.
A key step in this analysis is the identification of cardiac phases, particularly end-systole (ES) and end-diastole (ED), which are essential for functional quantification. 
ES frames depict the left ventricle (LV) near its minimum volume and are essential for estimating ejection fraction, whereas ED frames depict the LV near its maximum volume and support measurements of chamber size, wall thickness, and other structural indicators~\cite{lang2015recommendations}.
In point-of-care ultrasound (POCUS) settings, handheld echocardiography is increasingly used for rapid bedside evaluation~\cite{chakraborty2022practical}. 
However, compared with standard echocardiography, POCUS videos are often acquired under less controlled conditions, with greater variation in imaging quality, field of view, and probe motion. 
This further increases the difficulty of manual key-frame localization, motivating the development of automated methods for both conventional and POCUS echocardiography.

Existing methods for ES/ED detection can be broadly categorized into segmentation-based and end-to-end approaches:

1) Segmentation-based methods estimate ED/ES frames by first delineating cardiac structures and then identifying temporal extrema of ventricular size/shape. Although clinically interpretable, they typically require dense segmentation annotations and depend on reliable boundary estimation \cite{bernard2015standardized,zeng2023maef}. 

\begin{figure*}[t]
\includegraphics[width=\textwidth]{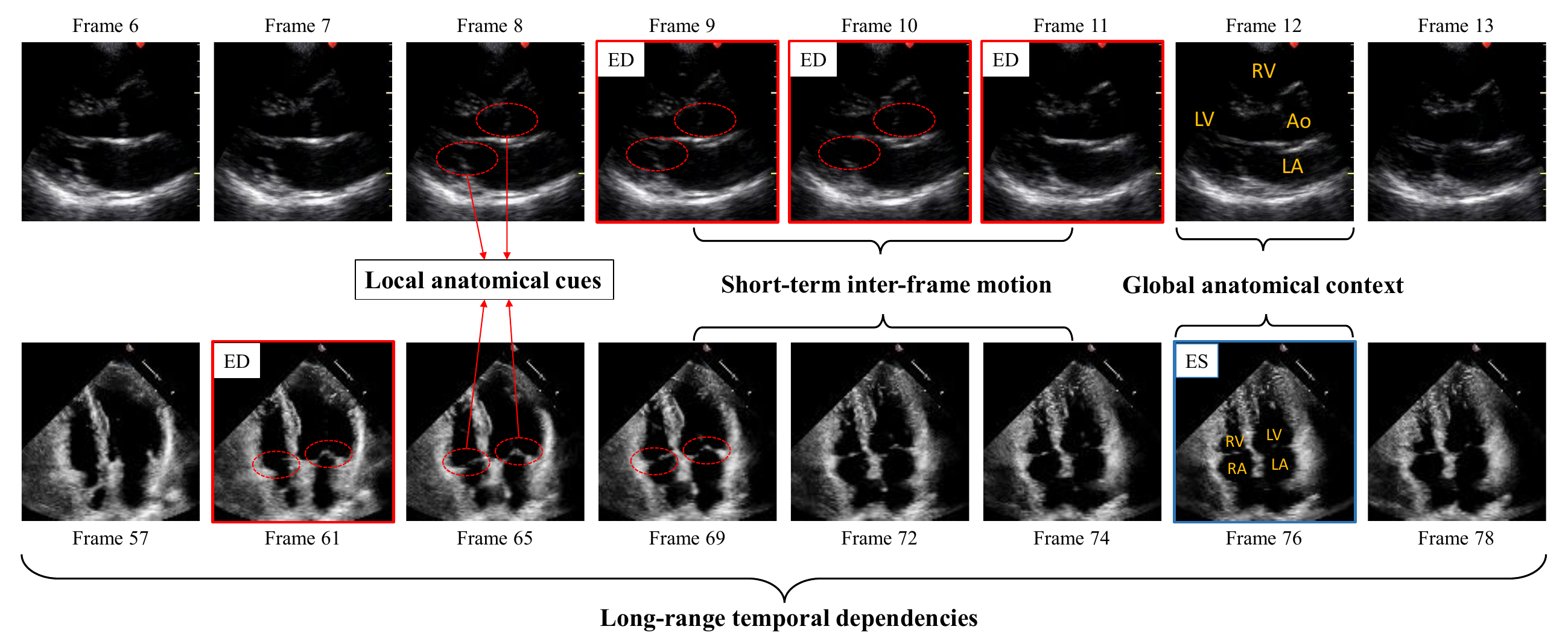}
\caption{Illustration of spatio-temporal cues for echocardiographic keyframe localization. 
The first row shows a representative PLAX POCUS sequence, and the second row shows a representative A4C EchoNet-Dynamic sequence. 
Red boxes indicate ED frames, and the blue box indicates an ES frame. 
Local anatomical cues include valve motion and endocardial boundary changes, while global anatomical context captures chamber-level structures. 
Abbreviations: ED, end-diastole; ES, end-systole; LV, left ventricle; RV, right ventricle; LA, left atrium; RA, right atrium; Ao, aorta.} \label{fig1}
\end{figure*}

2) End-to-end approaches predict frame-wise phase probabilities directly from image sequences, reducing the need for dense anatomical annotations \cite{dezaki2018cardiac,lane2021multibeat,pu2024hfsccd}. Recurrent and Transformer-based models are effective for modeling long-range temporal dependencies across the cardiac cycle. However, ED/ES localization also depends on short-term motion cues, 
including subtle changes in wall motion and valve movement across neighboring frames, as illustrated in Fig.~\ref{fig1}. Optical-flow-based methods encode such short-term motion and have shown promising performance \cite{lu2025optical}, but the additional motion-estimation stage increases computational cost and implementation complexity. 

We argue that short-term motion cues can be captured more efficiently by directly modeling temporal interactions between neighboring frames.
Moreover, reliable cardiac key-frame localization requires spatial information at multiple scales rather than evidence from a single anatomical structure. 
Besides, in reality, clinicians typically integrate local dynamic cues, such as valvular and myocardial wall motion, with global morphological context, including ventricular size and chamber visibility (Fig.~\ref{fig1}).
These observations suggest that an effective model should capture subtle frame-to-frame motion while preserving broader ventricular morphology, with both types of information consistently aligned across low- and high-level feature representations.

Inspired by the above insight, we formulate ED/ES localization as a multi-scale spatio-temporal alignment problem.
Instead of relying solely on sequence-level modeling, our framework models temporal changes within multi-scale spatial features, thereby preserving keyframe localization cues from both local structures and global ventricular morphology.
We propose MSTA-Mamba, adopting a Mamba-based backbone to capture long-range temporal dependencies and a Temporal Context Mixer (TCM) to capture short-term motion. 
To capture multi-scale spatial cues, we extract features from various stages of the backbone. 
The Spatio-Temporal Alignment (STA) module fuses these hierarchical features and aligns their temporal changes, enabling keyframe localization to use both local motion cues and global context. 
The Key Cycle Constraint Loss (KCCL) further regularizes the learned temporal representation with cardiac-cycle priors. Experiments on a private POCUS dataset and the public EchoNet-Dynamic \cite{ouyang2020video} show consistent improvements over representative methods. 
The POCUS dataset evaluation focuses on ED detection due to the clinical requirement, while EchoNet-Dynamic evaluates both ED and ES localization.

\section{Method}

\begin{figure*}[t]
\includegraphics[width=\textwidth]{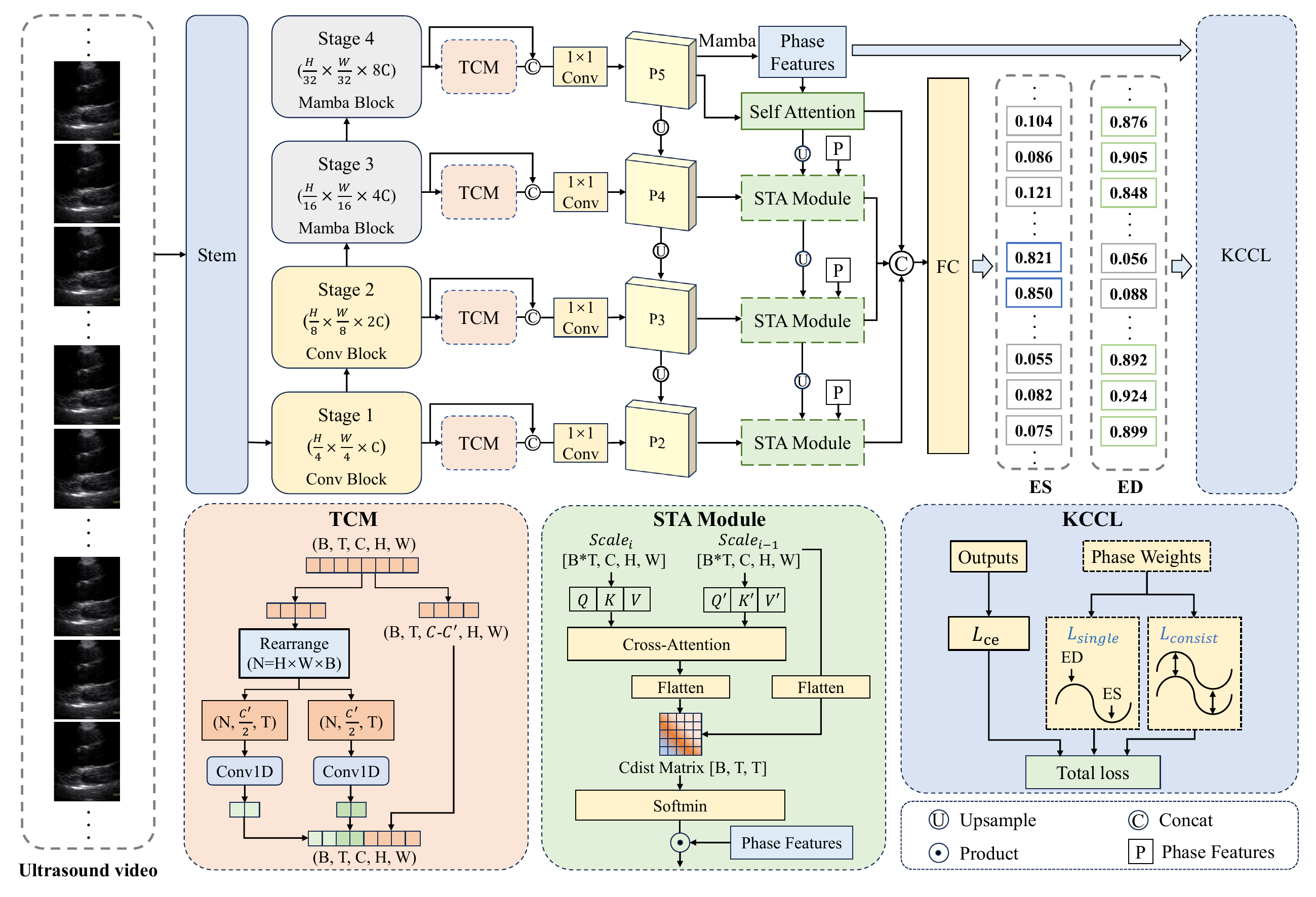}
\caption{Overview of the proposed MSTA-Mamba framework. The model consists of a MambaVision backbone, the Temporal Context Mixer (TCM), the Spatio-Temporal Alignment (STA) modules, and the Key Cycle Constraint Loss (KCCL) for ED/ES detection. FC denotes a fully connected layer. The stem denotes the initial patch embedding module of the backbone, composed of two stride-2 convolutional layers.} \label{fig2}
\end{figure*}

The overall architecture of MSTA-Mamba is illustrated in Fig.~\ref{fig2}. We adopt MambaVision \cite{hatamizadeh2025mambavision} as a strong hierarchical visual backbone because it provides multi-scale spatial features and long-range contextual modeling capacity, which are suitable for subsequent spatio-temporal modeling. Based on these long-range spatial representations, TCM captures short-term motion, while STA further integrates temporal dynamics with multi-scale spatial semantics to form coherent spatio-temporal features. Furthermore, KCCL is introduced to regularize the learned spatio-temporal representations. The network outputs frame-wise ED/ES prediction scores. More detailed descriptions are given below.

\subsection{Temporal Context Mixer (TCM)}

Given an input feature tensor 
$\mathbf{X} \in \mathbb{R}^{B \times T \times C \times H \times W}$ 
extracted from each backbone level, TCM aims to model short-term temporal dynamics while preserving spatial structure by avoiding temporal filtering on all feature channels. In our implementation, the four backbone levels have channel dimensions of 96, 192, 384, and 768, respectively.

Specifically, we partition the channel dimension into $G=n_{\mathrm{div}}$ equal groups, where $n_{\mathrm{div}}=8$ and each group contains $C_g=C/G$ channels. We denote the total number of temporally processed channels by $C'=2C_g=2C/G$. Therefore, each of the two temporal branches contains $C'/2=C_g$ channels, while the identity branch contains the remaining $C-C'$ channels. The channel index set of the $i$-th group is defined as
\begin{equation}
\mathcal{C}_i =
\{(i-1)C_g+1,\ldots,iC_g\},
\quad i=1,\ldots,G .
\label{eq:tcm_channel_index}
\end{equation}
Accordingly, the corresponding feature group is obtained by slicing $\mathbf{X}$ along the channel dimension:
\begin{equation}
\mathbf{X}^{(i)}
=
\mathbf{X}_{:,:, \mathcal{C}_i, :,:},
\quad i=1,\ldots,G .
\label{eq:tcm_channel_partition}
\end{equation}

Instead of applying temporal convolution to all channel groups, TCM deterministically selects the first two groups, i.e., $\mathbf{X}^{(1)}$ and $\mathbf{X}^{(2)}$, for temporal mixing. Together, these groups contain $C'=2C_g=2C/G$ channels, corresponding to $25\%$ of all channels when $G=8$. The remaining groups $\{\mathbf{X}^{(3)},\ldots,\mathbf{X}^{(G)}\}$, containing $C-C'$ channels in total, are kept unchanged through an identity branch to preserve stable spatial appearance cues.

For each selected group, temporal convolution is performed independently at each spatial location. Before convolution, each selected feature group is reshaped from
$\mathbb{R}^{B \times T \times (C'/2) \times H \times W}$
to
$\mathbb{R}^{N \times (C'/2) \times T}$:
\begin{equation}
\begin{aligned}
\mathbf{Z}^{(i)}
&=
\mathrm{Reshape}(\mathbf{X}^{(i)})
\in
\mathbb{R}^{N \times (C'/2) \times T}, \\
&\quad i\in\{1,2\},\quad N=BHW.
\end{aligned}
\label{eq:tcm_reshape}
\end{equation}
Then, a depth-wise 1D convolution is applied along the temporal dimension:
\begin{equation}
\widehat{\mathbf{X}}^{(i)}
=
\mathrm{Reshape}^{-1}
\left(
\mathrm{DWConv1D}(\mathbf{Z}^{(i)})
\right),
\quad i\in\{1,2\}.
\label{eq:tcm_dwconv}
\end{equation}
Here, $\mathrm{DWConv1D}$ uses kernel size $3$, padding $1$, and $C'/2$ groups, so each channel is temporally filtered independently without cross-channel mixing.

Finally, the TCM output is produced by concatenating the temporally enhanced groups and the unchanged groups along the channel dimension:
\begin{equation}
\mathbf{Y}
=
\mathrm{Concat}
\left[
\widehat{\mathbf{X}}^{(1)},
\widehat{\mathbf{X}}^{(2)},
\mathbf{X}^{(3)},\ldots,\mathbf{X}^{(G)}
\right].
\label{eq:tcm_output}
\end{equation}
The output $\mathbf{Y}$ has the same shape as the input $\mathbf{X}$, i.e.,
$\mathbf{Y}\in\mathbb{R}^{B\times T\times C\times H\times W}$.

\subsection{Spatio-Temporal Alignment (STA) Module}

STA aligns temporal dynamics with multi-scale spatial semantics for frame-wise ED/ES prediction. Given backbone features
$\{\mathbf{c}_i\}_{i=2}^{5}$ and their TCM-enhanced counterparts
$\{\mathbf{c}_{i,\mathrm{tcm}}\}_{i=2}^{5}$, it constructs a spatial
feature pyramid and injects aligned cardiac-phase information into
each level.

\textbf{Multi-scale spatial fusion.}
At each level, the raw and TCM-enhanced features are concatenated and
projected to $D=256$ channels:
\begin{equation}
\mathbf{l}_i
=
\phi_i\!\left(
\mathrm{Concat}
[\mathbf{c}_i,\mathbf{c}_{i,\mathrm{tcm}}]
\right),
\quad i\in\{2,3,4,5\},
\label{eq:sta_lateral_projection}
\end{equation}
where $\phi_i$ is a $1\times1$ convolution followed by batch
normalization and ReLU. A top-down pathway then produces:
\begin{align}
\mathbf{p}_5
&=\psi_5(\mathbf{l}_5), \nonumber\\
\mathbf{p}_i
&=\psi_i\!\left(
\mathbf{l}_i+\mathrm{Up}(\mathbf{p}_{i+1})
\right),
\quad i\in\{4,3,2\},
\label{eq:sta_top_down}
\end{align}
where $\mathrm{Up}(\cdot)$ denotes bilinear upsampling and $\psi_i$
is a $3\times3$ convolution followed by batch normalization and ReLU.

\textbf{Global phase modeling.}
The highest-level feature is spatially pooled and processed by a Mamba block to capture long-range cardiac-cycle dependencies:
\begin{equation}
\mathbf{q}
=
\mathrm{Mamba}\!\left(
\mathrm{Pool}_{s}(\mathbf{p}_5)
\right)
\in\mathbb{R}^{B\times T\times D},
\label{eq:sta_phase_mamba}
\end{equation}
where $\mathbf{q}$ is the global phase-aware representation.

\textbf{Multi-scale temporal alignment.}
Each pyramid feature is spatially pooled and reshaped as
$\mathbf{s}_i=\mathrm{Pool}_{s}(\mathbf{p}_i)
\in\mathbb{R}^{B\times T\times D}$.
Given $\mathbf{s}_i$ and the reference sequence $\mathbf{r}_i$ from
the preceding higher level, temporal alignment is performed by:
\begin{align}
\mathbf{D}_i
&=\mathrm{cdist}(\mathbf{s}_i,\mathbf{r}_i)
\in\mathbb{R}^{B\times T\times T}, \nonumber\\
\mathbf{A}_i
&=\mathrm{Softmin}(\mathbf{D}_i), \nonumber\\
\widetilde{\mathbf{s}}_i
&=\mathbf{A}_i\mathbf{r}_i ,
\label{eq:sta_temporal_alignment}
\end{align}
where Softmin is applied over the reference-time dimension. Thus, alignment is performed independently within each video, without cross-video comparisons.

\textbf{Phase-guided modulation.}
The aligned sequence and global phase representation generate a spatial prompt, which is broadcast and added to the corresponding pyramid feature:
\begin{align}
\mathbf{m}_i
&=\widetilde{\mathbf{s}}_i\odot\mathbf{q}, \nonumber\\
\widehat{\mathbf{p}}_i
&=\mathbf{p}_i+\mathrm{Broadcast}(\mathbf{m}_i),
\quad i\in\{2,3,4,5\},
\label{eq:sta_phase_modulation}
\end{align}
where $\odot$ denotes element-wise multiplication. Finally, the aligned features are resized to a common spatial resolution and concatenated:
\begin{equation}
\mathbf{F}_{\mathrm{STA}}
=
\mathrm{Concat}
[
\widehat{\mathbf{p}}_2,
\widehat{\mathbf{p}}_3,
\widehat{\mathbf{p}}_4,
\widehat{\mathbf{p}}_5
],
\label{eq:sta_final_fusion}
\end{equation}
which is fed into the prediction head to produce frame-wise ED and ES scores.

\subsection{Key Cycle Constraint Loss (KCCL)}

In this section, we introduce KCCL to jointly supervise frame classification and the phase-aware representation $\mathbf{w}\in\mathbb{R}^{B\times T\times D}$ produced by the global temporal module.

\textbf{Frame-wise classification.}
The model predicts background/ED for POCUS and background/ED/ES for EchoNet-Dynamic because POCUS has no ES annotations. Let $C$ be the corresponding number of classes, $\mathcal{V}$ the valid frame set, $\mathbf{o}_{b,t}$ the logits, and $y_{b,t}$ the label, we define the loss as:
\begin{equation}
\mathcal{L}_{\mathrm{ce}}
=
-\frac{1}{|\mathcal{V}|}
\sum_{(b,t)\in\mathcal{V}}
\log
\frac{\exp(o_{b,t}^{\,y_{b,t}})}
{\sum_{c=0}^{C-1}\exp(o_{b,t}^{\,c})}.
\label{eq:kccl_ce}
\end{equation}

\textbf{Key-phase anchoring.}
Consecutive positive frames belonging to the same annotation region are first grouped as one key-phase event, represented by its center frame. Let $e_b$ and $s_b$ denote the representative ED and ES indices in clip $b$, respectively. The channel-averaged phase response is:
\begin{equation}
\bar{w}_{b,t}
=
\frac{1}{D}\sum_{d=1}^{D}w_{b,t,d}.
\label{eq:kccl_phase_mean}
\end{equation}
Let $m_b^{\mathrm{ED}}$ and $m_b^{\mathrm{ES}}$ indicate the availability of ED and ES annotations. The anchor loss can be written as:
\begin{equation}
\mathcal{L}_{\mathrm{anchor}}
=
\frac{
\sum_{b}
\left[
m_b^{\mathrm{ED}}|\bar{w}_{b,e_b}-1|
+
m_b^{\mathrm{ES}}|\bar{w}_{b,s_b}|
\right]
}{
\sum_{b}
(m_b^{\mathrm{ED}}+m_b^{\mathrm{ES}})
+\epsilon
}.
\label{eq:kccl_anchor}
\end{equation}
The values 1 and 0 are distinct latent-phase anchors rather than physical cardiac measurements.

\textbf{Local rhythm regularization.}
We define the first-order latent temporal difference as followed:
\begin{equation}
\Delta\mathbf{w}_{b,t}
=
\mathbf{w}_{b,t}-\mathbf{w}_{b,t-1}.
\label{eq:kccl_phase_diff}
\end{equation}
Using the four-frame window preceding each key phase, the ED and ES regularizers are as followed:
\begin{align}
\mathcal{R}_{\mathrm{ED}}^{b}
&=
\underset{t=e_b-2,e_b-1}{\operatorname{Mean}}
\left[
\operatorname{ReLU}
\left(
\Delta\mathbf{w}_{b,t+1}
-
\Delta\mathbf{w}_{b,t}
\right)
\right],
\label{eq:kccl_ed_rhythm}
\\
\mathcal{R}_{\mathrm{ES}}^{b}
&=
\underset{t=s_b-2,s_b-1}{\operatorname{Mean}}
\left[
\operatorname{ReLU}
\left(
\Delta\mathbf{w}_{b,t}
-
\Delta\mathbf{w}_{b,t+1}
\right)
\right].
\label{eq:kccl_es_rhythm}
\end{align}
The mean is taken over the indicated positions and feature channels.
These terms constrain changes in the latent phase progression, not physical myocardial acceleration/deceleration. Averaging only over key phases with valid preceding windows gives $\mathcal{L}_{\mathrm{rhythm}}$. The single-cycle constraint is defined as:
\begin{equation}
\mathcal{L}_{\mathrm{single}}
=
\mathcal{L}_{\mathrm{anchor}}
+
\lambda_r\mathcal{L}_{\mathrm{rhythm}}.
\label{eq:kccl_single}
\end{equation}

\textbf{Cross-cycle consistency.}
Let $k_{b,i}^{\phi}$ be the center of the $i$-th event of phase
$\phi\in\{\mathrm{ED},\mathrm{ES}\}$, and let
$N_b^{\phi}$ be the number of its events. Valid adjacent same-phase pairs are
\begin{equation}
\mathcal{P}
=
\left\{
(b,\phi,i)
\,\middle|\,
1\leq i<N_b^{\phi}
\right\}.
\label{eq:kccl_pair_set}
\end{equation}
Their consistency loss is written as:
\begin{equation}
\mathcal{L}_{\mathrm{consist}}
=
\frac{1}{D|\mathcal{P}|}
\sum_{(b,\phi,i)\in\mathcal{P}}
\left\|
\mathbf{w}_{b,k_{b,i+1}^{\phi}}
-
\mathbf{w}_{b,k_{b,i}^{\phi}}
\right\|_2^2.
\label{eq:kccl_consistency}
\end{equation}
If $\mathcal{P}$ is empty, this term is zero. Because consecutive positive frames are merged into one event, only key phases from different cardiac cycles form consistency pairs.

The final objective can be defined as:
\begin{equation}
\mathcal{L}
=
\mathcal{L}_{\mathrm{ce}}
+
\alpha\mathcal{L}_{\mathrm{single}}
+
\beta\mathcal{L}_{\mathrm{consist}},
\label{eq:kccl_total}
\end{equation}
where $\lambda_r=0.5$, $\alpha=0.4$, and $\beta=0.2$.

Loss terms unsupported by the available annotations are omitted.
For POCUS, all ES terms are disabled, and ED consistency is used only when a clip contains at least two distinct ED events. EchoNet-Dynamic provides only one annotated ED--ES pair per video; hence,
$\mathcal{L}_{\mathrm{consist}}=0$ for EchoNet-Dynamic. Neighboring or label-dilated frames are never used as cross-cycle pairs.

\begin{table*}[!t]
\footnotesize
\centering
\caption{Performance comparison on the POCUS dataset and EchoNet-Dynamic dataset. MAE = mean absolute error; SD = standard deviation of MAE; Acc = accuracy; Sen = sensitivity; Prec = precision; F1 = harmonic mean of sensitivity and precision.} 
\label{tab:performance-comparison}
\begin{tabular}{lcccccc|cc}
\hline
Method & \multicolumn{6}{c}{Our POCUS Dataset} & \multicolumn{2}{c}{EchoNet-Dynamic} \\
\cline{2-9}
 & MAE $\downarrow$ & SD $\downarrow$ & Acc $\uparrow$ & Sen $\uparrow$ & Prec $\uparrow$ & F1 $\uparrow$ & MAE (ED) $\downarrow$ & MAE (ES) $\downarrow$ \\ \hline
DeepPhase \cite{farhad2023cardiac} & 3.988 & 4.235 & 0.695 & 0.498 & 0.201 & 0.287 & 4.445 & 5.758 \\
VideoMamba \cite{li2024videomamba} & 3.446 & 4.370 & 0.793 & 0.509 & 0.293 & 0.372 & 4.315 & 5.283 \\
CVC \cite{tasken2023automated} & 3.339 & 4.157 & 0.792 & 0.501 & 0.289 & 0.366 & 3.987 & 5.044 \\
C3D \cite{fiorito2018detection} & 2.787 & 3.409 & 0.785 & 0.599 & 0.299 & 0.435 & 3.042 & 3.828 \\
UVT \cite{reynaud2021ultrasound} & 2.807 & 5.365 & 0.858 & 0.519 & 0.427 & 0.469 & 3.368 & 4.432 \\
GRNNs \cite{dezaki2018cardiac} & 2.338 & 3.832 & 0.819 & 0.609 & 0.408 & 0.488 & 2.229 & 2.348 \\
OFM-UNet \cite{lu2025optical} & 2.272 & 3.678 & 0.828 & 0.613 & 0.409 & 0.491 & 2.072 & 2.444 \\
\textbf{Ours} & \textbf{1.267} & \textbf{2.906} & \textbf{0.891} & \textbf{0.667} & \textbf{0.605} & \textbf{0.635} & \textbf{1.868} & \textbf{2.036} \\ \hline
\end{tabular}
\end{table*}

\begin{table*}[!t]
\footnotesize
\centering
\caption{Ablation study of the proposed framework.}
\begin{tabular}{lcccccc|cc}
\hline
Method & \multicolumn{6}{c}{Our POCUS Dataset} & \multicolumn{2}{c}{EchoNet-Dynamic} \\
\cline{2-9}
 & MAE $\downarrow$ & SD $\downarrow$ & Acc $\uparrow$ & Sen $\uparrow$ & Prec $\uparrow$ & F1 $\uparrow$ & MAE (ED) $\downarrow$ & MAE (ES) $\downarrow$ \\ \hline
baseline & 1.924 & 3.162 & 0.844 & 0.667 & 0.465 & 0.548 & 2.179 & 2.764 \\
w/ TCM & 1.608 & 3.021 & 0.868 & 0.621 & 0.531 & 0.572 & 2.065 & 2.426 \\
w/ STA & 1.731 & 3.774 & 0.869 & \textbf{0.693} & 0.526 & 0.598 & 2.062 & 2.277 \\
w/ TCM+STA & 1.287 & 2.982 & 0.890 & 0.676 & 0.600 & 0.633 & 1.988 & 2.047 \\
\textbf{Ours} & \textbf{1.267} & \textbf{2.906} & \textbf{0.891} & 0.667 & \textbf{0.605} & \textbf{0.635} & \textbf{1.868} & \textbf{2.036} \\ \hline
\end{tabular}
\label{tab:performance-comparison-ablation}
\end{table*}

\section{Experimental Setups}

\subsection{Datasets}

\textbf{Adult POCUS echocardiography dataset.}
Our private dataset consists of 2,331 PLAX-view POCUS videos collected from 816 adults undergoing hypertension follow-up. All videos were acquired by a cardiologist using the same GE Vscan handheld ultrasound device for clinical evaluation of the thoracic aorta~\cite{wong2021pocket}. Each video contains 1--4 cardiac cycles and 11--62 frames, with a mean of 24.5 frames. As aortic root diameter is clinically measured at end-diastole, only ED frames were annotated. A trained operator identified the ED frame in every visible cardiac cycle according to ASE recommendations, resulting in 7,380 annotated ED frames. Each video was divided into non-overlapping 32-frame clips; shorter clips were padded, with a valid-frame mask used to exclude padded frames from loss computation and evaluation. Patient-level splitting at an approximately $8{:}2$ ratio yielded 1,854 training videos from 660 patients and 477 test videos from 156 patients.

\textbf{EchoNet-Dynamic dataset.}
EchoNet-Dynamic~\cite{ouyang2020video} contains 10,030 A4C echocardiography videos, each annotated with one ED and one ES frame. We followed the official training, validation, and test splits of 7,465, 1,288, and 1,277 videos, respectively. To handle variable video lengths, we constructed one 32-frame input clip per video around the annotated ED-to-ES interval. For intervals shorter than 32 frames, neighboring frames before ED and after ES were added until the required length was reached. The ED position was randomly shifted within a valid range while ensuring that ES remained inside the clip. To preserve a complete ED-to-ES phase, 74 videos whose intervals exceeded 32 frames were excluded, accounting for only 0.74\% of the dataset.

\begin{figure*}[!t]
\includegraphics[width=0.95\textwidth]{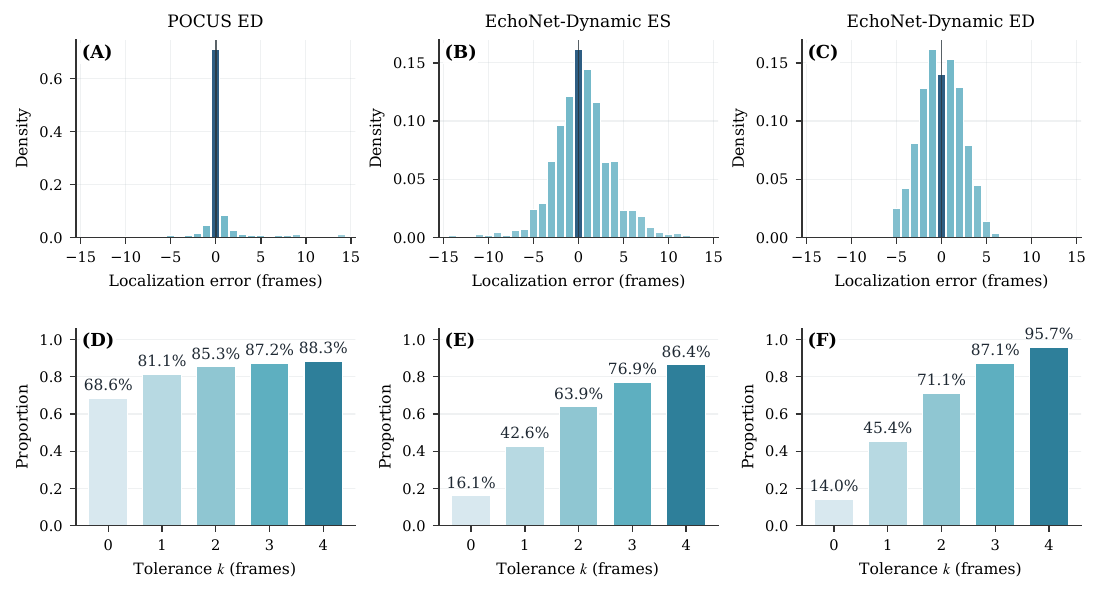}
\caption{Localization error distributions and tolerance-based accuracy on the POCUS and EchoNet-Dynamic datasets. (A–C) Frame-wise localization error distributions. (D–F) Accuracy within a k-frame tolerance window (k=0–4). Lower localization errors and higher tolerance-based accuracy indicate more precise temporal localization performance.} \label{fig3}
\end{figure*}

\subsection{Evaluation Metrics}

For adult POCUS, the frame with the highest ED probability is selected as the video-level keyframe. Thus, only one prediction is retained when multiple responses occur. Its localization error is the frame distance to the nearest annotated ED frame, and mean absolute error (MAE) and standard deviation (SD) are calculated across test videos, with each video as one independent statistical unit. Frame-level accuracy, sensitivity, precision, and F1-score are computed separately by thresholding the ED probabilities. Under strict matching, only exact matches are counted as true positives; additional detections are false positives, and missed annotations are false negatives. The argmax localization rule always returns one ED prediction per video.

For EchoNet-Dynamic, we report MAE for ED and ES localization, computed as the absolute frame distance between the predicted and ground-truth ED/ES frame indices. Since only one ED and one ES frame are provided for each video, frame-level matching metrics based on multiple valid keyframe annotations are not reported on this dataset.

\subsection{Implementation Details}

All experiments were implemented in PyTorch. For both datasets, each input clip contains 32 consecutive frames. The MambaVision backbone was initialized from the pretrained MambaVision-S-1K model. Models were trained and evaluated separately on each dataset. For the adult POCUS dataset, the model was trained for 50 epochs with a batch size of 4. For EchoNet-Dynamic, the model was trained for 40 epochs with a batch size of 16. We used the Adam optimizer with an initial learning rate of $1\times10^{-4}$ and a weight decay of $5\times10^{-4}$. The learning rate was updated using a cosine schedule with 5 warm-up epochs. During training, random cropping, horizontal/vertical flipping, and random rotation within $15^\circ$ were used for data augmentation. During validation and testing, only resizing and normalization were applied.

For the adult POCUS dataset, the prediction head was trained as a binary frame-wise classifier for ED/background classification. For EchoNet-Dynamic, the prediction head was trained as a three-class frame-wise classifier, including background, ED, and ES. Class-weighted cross-entropy was used to alleviate class imbalance caused by sparse keyframe annotations. The class weights were set to $[1.0, 5.0]$ for background/ED classification on the POCUS dataset and $[1.0, 10.0, 10.0]$ for background/ED/ES classification on EchoNet-Dynamic. The final training objective is defined in \eqref{eq:kccl_total}, with $\alpha=0.4$ and $\beta=0.2$. All experiments were conducted on a single NVIDIA A100 GPU with CUDA 11.8.

\section{Experimental Results}

\subsection{Performance Comparison on POCUS \& EchoNet-Dynamic}

For competing methods with publicly available implementations, we used the official code when available; otherwise, we reimplemented the method following the original paper. All methods were trained and evaluated using the same dataset splits and evaluation protocol. As shown in Table~\ref{tab:performance-comparison}, our method achieved consistently better performance on both the private POCUS dataset and the EchoNet-Dynamic dataset. On the POCUS dataset, our framework obtains the lowest MAE of 1.267 and SD of 2.906 among all compared methods. Compared with DeepPhase and VideoMamba, our method reduces the MAE from 3.988 and 3.446 to 1.267, respectively, indicating more accurate ED frame localization. In addition, our method achieves the highest F1-score of 0.635, with improved precision and competitive sensitivity, suggesting more reliable ED frame detection.

On the EchoNet-Dynamic dataset, our method also achieves the lowest MAE for both ED and ES keyframe localization, with MAEs of 1.868 and 2.036, respectively. Compared with the strong OFM-UNet, the ED MAE is reduced from 2.072 to 1.868, and the ES MAE is reduced from 2.444 to 2.036. These results demonstrate that the proposed spatio-temporal modeling strategy can generalize well across different echocardiography datasets and annotation settings.

\subsection{Ablation Study}

Table~\ref{tab:performance-comparison-ablation} reports the ablation study of the proposed framework. The baseline denotes a MambaVision-based frame-wise prediction model without TCM, STA, or KCCL. Starting from the baseline model, adding TCM reduces the MAE from 1.924 to 1.608 on the POCUS dataset, showing that short-term temporal motion modeling contributes to more accurate ED localization. Introducing STA improves the F1-score from 0.548 to 0.598 and achieves the highest sensitivity of 0.693 among the ablated variants, indicating that cross-scale spatio-temporal alignment helps detect more ED frames.

In addition, when TCM and STA are combined, the model achieves a substantial improvement over the baseline, reducing MAE from 1.924 to 1.287 and increasing F1-score from 0.548 to 0.633. The full model further improves MAE to 1.267 and F1-score to 0.635. Although the gain from KCCL is modest, it consistently improves localization error and precision, suggesting that cycle-aware supervision provides additional regularization for keyframe representation learning. Similar trends are observed on EchoNet-Dynamic, where the full model achieves the best ED and ES localization performance. 
The above reported results further verify the complementary contributions of TCM, STA, and KCCL.

\subsection{Results Visualization}
Figure~\ref{fig3} shows that localization errors on both datasets are concentrated near zero. On POCUS, exact-frame accuracy reaches 68.6\% and increases to 88.3\% within four frames. On EchoNet-Dynamic, the corresponding four-frame accuracies are 86.4\% for ES and 95.7\% for ED, further demonstrating the temporal localization accuracy of MSTA-Mamba.

\begin{table}[!t]
\centering
\caption{Inference throughput of MSTA-Mamba on a single NVIDIA A100 GPU. Throughput was measured with batch size 1 after 20 warm-up iterations and averaged over 100 forward passes. Each input clip contains 32 frames.}
\label{tab:runtime}
\begin{tabular}{lccc}
\hline
Setting & Resolution & Frames/clip & Throughput \\
\hline
POCUS & $224 \times 224$ & 32 & 13.533 clips/s \\
EchoNet-Dynamic & $112 \times 112$ & 32 & 33.553 clips/s \\
\hline
\end{tabular}
\end{table}

\subsection{Runtime Analysis}

To characterize inference efficiency, we tested the throughput of MSTA-Mamba with batch size 1 on one NVIDIA A100 GPU. Each input clip contains 32 frames, and the model contains 59.587M trainable parameters. As shown in Table~\ref{tab:runtime}, MSTA-Mamba achieves 13.533 clips/s on POCUS clips at $224 \times 224$ resolution and 33.553 clips/s on EchoNet-Dynamic clips at $112 \times 112$ resolution. 
These results provide a quantitative characterization of the current GPU inference cost, showing the effectiveness of our MSTA-Mamba.

\section{Conclusion}

In this work, we presented MSTA-Mamba, a multi-scale spatio-temporal framework for ED localization in PLAX POCUS videos and ED/ES localization in A4C echocardiography. Built upon MambaVision, the proposed framework captures long-range temporal dependencies while using the Temporal Context Mixer to model short-term inter-frame motion. The Spatio-Temporal Alignment module integrates temporal dynamics with multi-scale anatomical features, and the Key Cycle Constraint Loss further regularizes cardiac-phase representations using cycle-aware priors.

Experiments on the private POCUS dataset and public EchoNet-Dynamic dataset demonstrate that MSTA-Mamba consistently outperforms representative methods in keyframe localization. These results highlight the importance of jointly modeling temporal cardiac dynamics and multi-scale spatial cues. Future work will extend the framework to multi-view ED/ES localization and investigate real-time deployment and cross-device, multi-center validation.

\section*{Acknowledgment}
This work was supported by the National Natural Science Foundation of China (No. 62376267), the Beijing Natural Science Foundation (No. L253019), and the InnoHK project.

\enlargethispage{\baselineskip}

\bibliographystyle{splncs04}
\bibliography{MyBib}

\end{document}